\pdfoutput=1
\documentclass{article}

\usepackage{microtype}
\usepackage{graphicx}
\usepackage{booktabs}
\usepackage{tikz}
\usetikzlibrary{arrows.meta,positioning}
\usepackage{xcolor}
\definecolor{ink}{HTML}{123C60}
\definecolor{teal}{HTML}{066966}

\usepackage{hyperref}
\hypersetup{colorlinks=true,linkcolor=ink,citecolor=teal,urlcolor=ink,pdfauthor={Ruian Zeng},pdftitle={Beyond VC Dimension: Sequential Prediction with Abstention under Adaptive Injections}}

\usepackage[preprint]{icml2026}

\usepackage{amsmath}
\usepackage{amssymb}
\usepackage{amsthm}

\theoremstyle{plain}
\newtheorem{theorem}{Theorem}
\newtheorem{proposition}[theorem]{Proposition}
\newtheorem{lemma}[theorem]{Lemma}
\theoremstyle{definition}
\newtheorem{definition}[theorem]{Definition}

\newcommand{\F}{\mathcal F}
\newcommand{\X}{\mathcal X}
\newcommand{\E}{\mathbb E}
\newcommand{\PP}{\mathbb P}
\newcommand{\D}{D_{\mathrm{pair}}}
\newcommand{\HH}{\mathcal H}
\newcommand{\GG}{\mathcal G}
\newcommand{\II}{\mathcal I}
\newcommand{\RR}{\mathfrak R}
\newcommand{\ind}{\mathbf 1}
\newcommand{\VC}{\operatorname{VC}}
\newcommand{\LD}{\operatorname{Ldim}}
\newcommand{\KL}{\operatorname{KL}}

\newcommand{\Rset}{\mathbb R}

\newcommand{\lead}[1]{\par\smallskip\noindent\textbf{#1.}\enspace}
\newcommand{\appref}[1]{Appendix~\ref{#1}}
\newcommand{\thref}[1]{Theorem~\ref{#1}}
\newcommand{\lemref}[1]{Lemma~\ref{#1}}
\newcommand{\defref}[1]{Definition~\ref{#1}}
\newcommand{\propref}[1]{Proposition~\ref{#1}}
\newcommand{\secref}[1]{Section~\ref{#1}}
\newcommand{\arx}[1]{\href{https://arxiv.org/abs/#1}{arXiv:#1}}
\allowdisplaybreaks[2]
\icmltitlerunning{Beyond VC Dimension: Sequential Prediction with Abstention under Adaptive Injections}

\begin{document}

\twocolumn[
  \icmltitle{Beyond VC Dimension: Sequential Prediction\\
    with Abstention under Adaptive Injections}

  \begin{icmlauthorlist}
    \icmlauthor{Ruian Zeng}{thu}
  \end{icmlauthorlist}

  \icmlaffiliation{thu}{Tsinghua University, Beijing, China}

  \icmlcorrespondingauthor{Ruian Zeng}{zra26@mails.tsinghua.edu.cn}

  \icmlkeywords{Statistical learning theory, online learning, abstention learning, distribution-free learning, adaptive adversaries, VC dimension}

  \vskip 0.3in
]

\printAffiliationsAndNotice{}

\begin{abstract}
We study realizable sequential binary prediction in which an adversary injects arbitrary corrupted instances into independent draws from an unknown distribution $\mu$. At each round, the learner outputs a binary label or abstains, paying unit cost for every mistake and unit cost for abstaining on clean draws. Against oblivious adversaries, finite VC dimension suffices for sublinear error, while existing guarantees against adaptive adversaries require auxiliary structural assumptions. Resolving an open question of Yu and Blanchard (2026), we construct one countable class of VC dimension two forcing expected error $T/2$ at every horizon $T$. The lower bound holds under full feedback with pre-sampled injection times and action-ignoring injections. To characterize adaptive learnability, we introduce the forest pairing dimension through opposite-label matchings in finite multisets of trees with fixed clean pools. A class admits sublinear error against adaptive adversaries if and only if its forest pairing dimension is finite, separating learnability from finite reduction dimension. Any strict advantage over random guessing at one finite horizon implies a polynomial error bound $O(T^{1-\gamma})$ for some $\gamma>0$ under full or censored feedback.
\end{abstract}

\section{Introduction}

We study sequential binary classification in which a learner observes instances $X_1,\ldots,X_T\in\X$ one by one and predicts a label before seeing each outcome $Y_t\in\{0,1\}$. Classical learning theory analyzes this problem under two standard regimes. In the stochastic PAC regime, instances are drawn independently from an unknown distribution $\mu$, and learnable classes $\F\subseteq\{0,1\}^{\X}$ are characterized by finite Vapnik--Chervonenkis dimension \citep{vc,valiant}. In the adversarial online regime, where no distributional assumption restricts the input stream, sublinear mistake bounds require finite Littlestone dimension \citep{littlestone,bendavid}. Finite Littlestone dimension fails even for one-dimensional threshold functions on $[0,1]$.

That gap between statistical and adversarial learnability has motivated intermediate models relaxing independent sampling while retaining sublinear guarantees. One line of work studies distributionally constrained and smoothed adversaries, where each input law has controlled density or smoothness relative to a base measure \citep{rst,block,haghtalab,bk}. A second line equips the learner with an abstention option on uncertain or out-of-distribution inputs \citep{chow,bartlett,cortes,zhang}. Under fixed-cost rejection models \citep{chow,cortes}, paying a positive constant for every abstention still forces linear loss whenever corruptions occupy a constant fraction of rounds.

\lead{Distribution-free sequential learning with abstentions}
To handle streams with arbitrarily many adversarial corruptions, \citet{goel} introduced a sequential abstention model combining clean draws with arbitrary injections. At each round, an environment either draws a clean instance independently from a fixed distribution $\mu$ or injects an arbitrary point in $\X$. The learner does not observe which operation occurred, and every instance receives its realizable label $Y_t=f(X_t)$ from a fixed target $f\in\F$. Misclassifications incur unit cost on all rounds, while abstentions incur unit cost only on clean draws from $\mu$. Abstaining on injected instances is free, making sublinear total error possible even when most rounds are corrupted.

When the clean distribution $\mu$ is known to the learner in advance, finite VC dimension $d$ suffices against adaptive adversaries. \citet{goel} designed shattering-probability potential learners achieving $O(d^2\log T)$ mistakes and $O(1)$ expected clean abstentions. \citet{blanchard} tightened this known-distribution mistake bound to $O(d\log(2T))$ via a weighted shattering potential, settling the linear-in-$d$ conjecture of \citet{goel}. Assuming full knowledge of $\mu$ departs from distribution-free PAC learning, where Empirical Risk Minimization requires no prior knowledge of $\mu$. As an initial distribution-free step, \citet{goel} showed that VC-$1$ classes and axis-aligned rectangles remain learnable without knowing $\mu$.

Recent work has systematically studied distribution-free learning when $\mu$ is unknown. Against oblivious adversaries, who fix corruption times and injected instances before round~$1$, \citet{yu} proved that finite VC dimension guarantees sublinear error. Their algorithm combines empirical shattering estimates with an online boosting wrapper. \citet{edelman} and \citet{blanchard} sharpened these oblivious guarantees to the tight minimax rate $\Theta(\min\{T,\sqrt{dT}\})$ and mistake--abstention product $\Theta(dT)$ under full and censored feedback.

Turning to adaptive adversaries, whose injections may depend on earlier clean draws and learner predictions, existing distribution-free results require assumptions beyond finite VC dimension. \citet{yu} introduced $\ell$-reduction dimension to cap how many distinct version-space projections arise on $n$ points after conditioning on $\ell$ labeled examples. They obtained polynomial sublinear error whenever the $O(d^2\log T)$-reduction dimension is finite, and \citet{blanchard} improved the resulting exponents via age-weighted shattering potentials. In the agnostic setting, \citet{montasser} derived adaptive bounds parameterized by worst-distribution hypothesis-bracket covering numbers and endpoint VC dimension. Whether extra structural conditions are necessary against adaptive adversaries was posed as an open question by \citet[following Theorem~7 and Section~6]{yu} and reiterated by \citet[Section~7]{blanchard} and \citet[Section~7]{montasser}:
\begin{quote}
\emph{Can $\mathrm{poly}(d)T^{1-\Omega(1)}$ misclassification and clean abstention errors be achieved for every function class of finite VC dimension $d$ against adaptive adversaries, without prior knowledge of $\mu$?}
\end{quote}

\lead{Our contributions}
We resolve this open question and characterize distribution-free learnability against adaptive adversaries.

First, finite VC dimension fails to guarantee sublinear error against adaptive adversaries once $d\ge2$. We construct one countable class $\F_2$ of VC dimension two forcing expected error at least $T/2$ at every horizon $T\ge1$ (\thref{th:negative}). Equality holds even with finite-support clean laws, pre-sampled source bits, and action-ignoring injections. Paired with a deterministic $\Theta(\sqrt T)$ algorithm at $d=1$, \thref{th:negative} establishes a sharp threshold between $d=1$ and $d\ge2$ (Table~\ref{tab:vc}).

Second, we introduce the forest pairing dimension $\D(\F)$ (\secref{sec:forest}) via opposite-label matchings in finite multisets of fixed-pool trees. Every class satisfies $\VC(\F)\le \D(\F)\le 4\LD(\F)$, while $\D(\F)$ strictly separates adaptive learnability from finite reduction dimension (\propref{prop:sep}). In \secref{sec:sep}, two classes sharing $\VC=2$, $\LD=\infty$, and $D_\ell=\infty$ for all $\ell\ge1$ attain minimax errors $\Theta(\log(1+T))$ and $T/2$.

Third, \thref{th:main} proves that $\D(\F)<\infty$ is necessary and sufficient for sublinear error against adaptive adversaries (\secref{sec:amp}). Any single-horizon advantage $R_k(\F)<k/2$ implies a polynomial rate $O(T^{1-\gamma})$ for some $\gamma>0$ under full and censored feedback, ruling out rates such as $\Theta(T/\log T)$. Nested prefix-tree classes sharing identical $(\VC(\F),\D(\F))$ attain $\Theta_d(1)$, $\Theta_d(\log(1+T))$, and $\Theta(\min\{T,\sqrt{dT}\})$ errors (\propref{prop:rates}).

\section{Preliminaries}\label{sec:model}

\lead{Abstention learning setup}
Let $\X$ be a nonempty countable instance domain, and let $\varnothing\ne\F\subseteq\{0,1\}^{\X}$ be a hypothesis class known to the learner along with the horizon $T\ge1$. Following \citet{goel} and \citet{yu}, an environment fixes an unknown target function $f\in\F$ and an unknown clean distribution $\mu$ over $\X$ before round~$1$. At each round $t\in[T]:=\{1,\ldots,T\}$:
\begin{enumerate}
\item The environment selects a source indicator $C_t\in\{0,1\}$ from the interaction history.
\item If $C_t=1$, a clean instance $X_t\sim\mu$ is drawn independently of the past. If $C_t=0$, the environment injects an arbitrary instance $X_t\in\X$.
\item Seeing $X_t$ without $C_t$, the learner outputs $\widehat Y_t\in\{0,1,\bot\}$ using private randomness, where $\bot$ denotes abstention.
\item Under full feedback, the learner observes $Y_t=f(X_t)$. Under censored feedback, $Y_t$ is revealed only when $\widehat Y_t\in\{0,1\}$.
\end{enumerate}
Commitment to $C_t$ precedes both the fresh draw from $\mu$ when $C_t=1$ and the learner's round-$t$ private coins. Every label satisfies $Y_t=f(X_t)$ even on injected rounds, and the number of injections is unconstrained. Over $T$ rounds, the misclassification error, clean abstention error, and full-feedback minimax expected error are
\begin{align*}
 M_T&=\sum_{t=1}^T\ind\{\widehat Y_t\notin\{Y_t,\bot\}\},\\
 A_T&=\sum_{t=1}^TC_t\ind\{\widehat Y_t=\bot\},\\
 R_T(\F)&=\inf_L\sup_E\E_{L,E}[M_T+A_T],
\end{align*}
where $L$ ranges over randomized full-feedback learners and $E$ over adaptive environments. Write $R_T^{\mathrm{cens}}(\F)$ when $L$ is restricted to censored-feedback learners, omitting $\F$ when fixed. Fair coin flipping without abstaining gives $R_T(\F)\le R_T^{\mathrm{cens}}(\F)\le T/2$. Because $\max\{\sup_E\E M_T,\sup_E\E A_T\}$ lies between $R_T(\F)/2$ and $R_T(\F)$, simultaneous sublinear bounds on $\E M_T$ and $\E A_T$ hold if and only if $R_T(\F)=o(T)$.

\begin{definition}[Oblivious and adaptive adversaries]\label{def:adv}
An environment is \emph{oblivious} if it fixes all source bits $C_1,\ldots,C_T$ and injected points before round~$1$. An environment is \emph{adaptive} if its round-$t$ choice may depend on $(f,\mu)$, past clean draws, and past learner outputs.
\end{definition}

All results hold on arbitrary domains when $\mu$ has finite support, while \appref{app:borel} treats Borel measurable strategies on standard Borel spaces. Unmarked logarithms are natural.

\lead{Complexity notions for function classes}
For any subset $S\subseteq\X$, write $\F|_S=\{f|_S:f\in\F\}$ for the labelings realized by $\F$ on $S$.

\begin{definition}[VC dimension]\label{def:vc}
A finite set $S\subseteq\X$ is \emph{shattered} by $\F$ if $|\F|_S|=2^{|S|}$. The \emph{VC dimension} $\VC(\F)$ is the largest size of a finite shattered set, or $\infty$ if arbitrarily large finite sets are shattered.
\end{definition}

In online classification without abstention, optimal deterministic mistake bounds equal the Littlestone dimension $\LD(\F)$ \citep{littlestone}, the largest depth of a shattered binary tree. By Sauer--Shelah \citep{sauer,shelah}, $|\F|_S|=O(|S|^d)$ whenever $\VC(\F)=d<\infty$. For any labeled set $A\subseteq\X\times\{0,1\}$, write $\F\cap A=\{f\in\F:f(x)=y\text{ for all }(x,y)\in A\}$. \citet[Definition~6]{yu} controlled post-constraint projections $(\F\cap A)|_S$ via the following parameter.

\begin{definition}[Reduction dimension]\label{def:red}
Fix $\ell\ge1$ and $\F\subseteq\{0,1\}^{\X}$. Its \emph{$\ell$-reduction dimension} $D_\ell(\F)$ is the smallest integer $D\ge1$ such that every $n\ge D$ and $x_1,\ldots,x_n\in\X$ satisfy
\[
 \big|\big\{(\F\cap A)|_{\{x_1,\ldots,x_n\}}:\ A\subseteq\X\times\{0,1\},\ |A|\le\ell\big\}\big|\le n^D .
\]
Set $D_\ell(\F)=\infty$ when no finite $D$ satisfies this bound.
\end{definition}
Linear halfspaces in $\Rset^p$, axis-aligned rectangles, bounded-size subsets, and VC-$1$ classes satisfy $D_\ell(\F)=O_{p,d}(\ell)$ \citep{yu}.

\section{Main results}\label{sec:results}

\subsection{Lower bound for finite-VC classes}

Our first result settles the open question of \citet{yu,blanchard,montasser} in the negative for $d\ge2$. We prove the lower bound in \secref{sec:bad} and establish the VC-$1$ rate in \appref{app:examples}.

\begin{theorem}\label{th:negative}
There exists a countable class $\F_2$ on a countable domain with $\VC(\F_2)=2$ such that $R_T(\F_2)=T/2$ for every horizon $T\ge1$. Equality persists when clean distributions have finite support, source indicators are sampled before round~$1$, and injections ignore learner actions. At VC dimension one, $\sup_{\VC(\F)\le1}R_T(\F)=\Theta(\sqrt T)$.
\end{theorem}

On $\F_2$, both the domain and the hypothesis class stay fixed across all horizons, while the worst-case environment depends on $T$. No randomized full-feedback learner improves asymptotically on fair coin flipping, as summarized in Table~\ref{tab:vc}. Full feedback dominates censored feedback, giving $R_T^{\mathrm{cens}}(\F_2)=T/2$ at every horizon as well. Every environment in \thref{th:negative} is realizable with zero comparator error, ruling out VC-only sublinear excess error in the agnostic model of \citet{montasser}.

\begin{table*}[t]
\centering
\caption{Minimax total error $\sup_{\VC(\F)\le d}R_T(\F)$ at horizon $T$ for unknown $\mu$. Fair coin flipping achieves $T/2$ on every class.}\label{tab:vc}
\vskip 0.1in
\begin{tabular}{@{}lll@{}}
\toprule
VC budget $d$ & Oblivious adversaries \citep{blanchard} & Adaptive adversaries (this work)\\
\midrule
$d=1$ & $\Theta(\sqrt T)$ & $\Theta(\sqrt T)$\\
$d\ge2$ & $\Theta(\min\{T,\sqrt{dT}\})$ & $T/2$\\
\bottomrule
\end{tabular}
\end{table*}

Comparing \thref{th:negative} with \defref{def:adv} isolates the minimal adaptivity required to defeat finite VC dimension. Our adversary fixes the joint law of $C_1,\ldots,C_T$ before round~$1$ and ignores all learner outputs. Each injected point depends only on the finite tuple of clean draws realized earlier in the stream. At $d=1$, laminar disagreement sets support an exponential-weight predictor with $O(\sqrt T)$ total error (\appref{app:examples}). At $d=2$, finite group covers \citep{abo} pair clean negatives with prefix-matched injected positives without shattering any triple (\secref{sec:bad}).

\subsection{Characterization of adaptive learnability}

In \secref{sec:forest}, we define the forest pairing dimension $\D(\F)$ (\defref{def:dim}) through opposite-label matchings across finite multisets of fixed-pool trees. Proved in \secref{sec:amp}, finiteness of $\D(\F)$ is equivalent to polynomial sublinear error.

\begin{theorem}\label{th:main}
Let $\D(\F)$ denote the forest pairing dimension in \defref{def:dim}. The following four statements are equivalent:
\begin{enumerate}
\item $\D(\F)<\infty$.
\item $R_k(\F)<k/2$ for some integer $k\ge1$.
\item $R_T(\F)=o(T)$.
\item $R_T(\F)=O(T^{1-\gamma})$ for some $\gamma>0$.
\end{enumerate}
Whenever $D=\D(\F)<\infty$, every horizon $T\ge1$ satisfies
\begin{equation}\label{eq:power}
 R_T(\F)\le \min\left\{\frac T2,\ 5T^{1-1/(49+2\log(D+1))}\right\}.
\end{equation}
Whenever $\D(\F)=\infty$, every horizon $T\ge1$ satisfies $R_T(\F)=T/2$. Under censored feedback, $R_T^{\mathrm{cens}}(\F)=o(T)$ holds if and only if $\D(\F)<\infty$, in which case $R_T^{\mathrm{cens}}(\F)=O(T^{1-\gamma'})$ for some $\gamma'>0$.
\end{theorem}

Equivalence of~(2) and~(4) rules out intermediate sublinear rates such as $\Theta(T/\log T)$ for every hypothesis class. Multiscale block extraction (\lemref{lem:quant}) converts any slower-than-polynomial decay at large $T$ into a valid $k$-round environment of risk above $0.27k$. In \appref{app:strategies}, pointwise rounding gives a deterministic full-feedback learner of error at most $3R_T(\F)$, alongside the censored-feedback reduction and pathwise mistake caps. On $s$-row finite tables of bit-length $N$, a rational linear program computes $\D(\F)$ in $N^{O(\log^2(2s))}$ time.

\subsection{Separations beyond reduction dimension}

Proved in \secref{sec:sep}, finite reduction dimension is unnecessary for adaptive learnability, and $(\VC(\F),\LD(\F),(D_\ell(\F))_{\ell\ge1})$ cannot separate logarithmic from linear error.

\begin{proposition}\label{prop:sep}
There exists a countable class $\F_{\mathrm{star}}$ with $\VC(\F_{\mathrm{star}})=2$, $\D(\F_{\mathrm{star}})\le8$, and $D_1(\F_{\mathrm{star}})=\infty$ admitting a deterministic two-mistake learner without abstention. Disjoint unions with rational thresholds and with $\F_2$ form two classes $\F_{\mathrm{learn}}$ and $\F_{\mathrm{hard}}$. Both satisfy $\VC=2$, $\LD=\infty$, and $D_\ell=\infty$ for all $\ell\ge1$, while $R_T(\F_{\mathrm{learn}})=\Theta(\log(1+T))$ and $R_T(\F_{\mathrm{hard}})=T/2$.
\end{proposition}

Within $\D(\F)<\infty$, \appref{app:examples} shows that $(\VC(\F),\D(\F))$ still permits distinct asymptotic growth rates in $T$.

\begin{proposition}\label{prop:rates}
For every integer $d\ge1$, there exist nested countable classes $\mathcal G_d\subset\mathcal H_d\subset\mathcal P_d$ sharing $\VC(\mathcal G_d)=\VC(\mathcal H_d)=\VC(\mathcal P_d)=d$ and $\D(\mathcal G_d)=\D(\mathcal H_d)=\D(\mathcal P_d)=\Theta(d)$ such that
\begin{align*}
 R_T(\mathcal G_d)&=\Theta_d(1),\qquad
 R_T(\mathcal H_d)=\Theta_d(\log(1+T)),\\
 R_T(\mathcal P_d)&=\Theta(\min\{T,\sqrt{dT}\}).
\end{align*}
\end{proposition}

Combining $\mathcal P_d$ in \propref{prop:rates} with \eqref{eq:power} brackets $\RR_D(T):=\sup_{\D(\F)\le D}R_T(\F)$ for large $D$ by
\begin{equation}\label{eq:gap}
\begin{aligned}
 c\min\{T,\sqrt{DT}\}&\le \RR_D(T)\\
 &\le \min\left\{\frac T2,\ 5T^{1-1/(49+2\log(D+1))}\right\},
\end{aligned}
\end{equation}
for an absolute constant $c>0$. Thus $\RR_{D_T}(T)=o(T)$ whenever $D_T=T^{o(1)}$. A family of classes admits a common bound $CT^{1-\gamma}$ with $\gamma>0$ if and only if $\D$ is uniformly bounded across the family. Closing the exponent gap in \eqref{eq:gap} and determining whether any learnable class exceeds $O(\sqrt T)$ error remain open.

\section{Impossibility of sublinear error for general VC classes}\label{sec:bad}

To prove the lower bound in \thref{th:negative}, fix $N\ge T\ge1$. Each environment in our finite family assigns label~$0$ to $N$ clean pool points and label~$1$ to prefix-dependent injection points. Pairing a clean negative in one environment with an injected positive in another identifies points across environments, risking shattered triples. We control all pairwise overlaps at once through a finite group cover.

\subsection{Simultaneous extension via finite group covers}

Let $(\sigma_e)_{e\in E}$ be a finite family of partial bijections on a finite set $S$. A word $w$ over $E$ and formal inverses acts on $S$ from left to right, with inverse letters acting by $\sigma_e^{-1}$. Denote this partial map by $\sigma_w$. Its domain is the set of points on which every step of $w$ is defined.

\begin{lemma}\label{lem:group}
There exists a finite group $G$ generated by $(g_e)_{e\in E}$ such that each $g\in G$ admits a word $w_g$ with $[w_g]_G=g$ satisfying
\[
     [v]_G=g\quad\Longrightarrow\quad \sigma_v\subseteq\sigma_{w_g}.
\]
Here inclusion compares graphs of partial maps.
\end{lemma}
\begin{proof}
We apply the finite $F$-inverse cover theorem of \citet[Theorem~2.4, its proof, and Lemma~2.5]{abo}. Let $M$ be the inverse monoid generated by $(\sigma_e)_{e\in E}$ and the empty word. Extend each $\sigma_e$ separately to a permutation of $S$, generating a finite permutation group $Q$. Any word of value $1_Q$ acts as the identity on its domain, verifying the idempotent hypothesis of Theorem~2.4 in \citet{abo}. Lemma~2.5 there supplies the auxiliary group.

That construction produces a finite group $G$, denoted $H$ in \citet{abo}, and the cover of pairs $([w]_G,\sigma_w)\in G\times M$. In their proof, the classes of the minimum group congruence are the fibers over $g\in G$, each containing a greatest element under the natural restriction order of $M$. For partial bijections, restriction multiplies by a domain identity and coincides with graph inclusion. Choosing $w_g$ for the greatest pair over $g$ proves the claim.
\end{proof}

Take the quotient of $G\times S$ by the equivalence relation generated by
\[
 (g,s)\sim(gg_e,\sigma_e(s))\qquad (s\in\operatorname{dom}\sigma_e),
\]
writing $[g,s]$ for each class. Comparing any word of value $1_G$ with the empty word in \lemref{lem:group} shows that $s\mapsto[g,s]$ is injective for each $g\in G$. Whenever $[g,s_i]=[h,t_i]$ holds for $i=1,2$, both chains produce words of value $g^{-1}h$, so $w_{g^{-1}h}$ in \lemref{lem:group} carries $s_1$ to $t_1$ and $s_2$ to $t_2$ simultaneously.

\subsection{Prefix-indexed quotient environments}

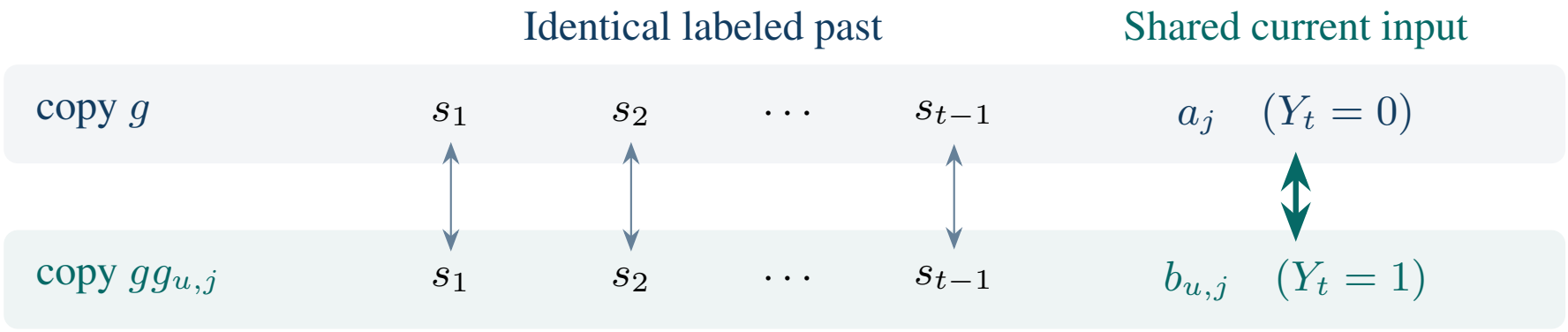
\begin{figure*}[t]
\centering
\begin{tikzpicture}[font=\small,>=Stealth]
 \fill[ink!5,rounded corners=3pt] (0,.08)rectangle(11.7,.82);
 \fill[teal!7,rounded corners=3pt] (0,-1.16)rectangle(11.7,-.42);
 \node[anchor=west,text=ink] at (.12,.45) {copy $g$};
 \node[anchor=west,text=teal] at (.12,-.79) {copy $gg_{u,j}$};
 \foreach \x/\txt in {3.35/s_1,4.7/s_2,7.12/s_{t-1}}{
 \node (a) at (\x,.45) {$\txt$};
 \node (b) at (\x,-.79) {$\txt$};
 \draw[<->,ink!65] (a)--(b);}
 \node at (5.9,.45) {$\cdots$}; \node at (5.9,-.79) {$\cdots$};
 \node[ink] (top) at (9.68,.45) {$a_j\quad (Y_t=0)$};
 \node[teal] (bot) at (9.68,-.79) {$b_{u,j}\quad (Y_t=1)$};
 \draw[<->,line width=1.2pt,teal] (top)--(bot);
 \node[ink] at (5.24,1.08) {Identical labeled past};
 \node[teal] at (9.68,1.08) {Shared current input};
\end{tikzpicture}
\caption{Quotient identification between copies $g$ and $gg_{u,j}$ after prefix $u$. Vertical arrows link roles at the same quotient point, matching past roles $s_1,\ldots,s_{t-1}$ and pairing clean role $a_j$ ($Y_t=0$) with injection role $b_{u,j}$ ($Y_t=1$).}\label{fig:pair}
\end{figure*}

A history is a string $u$ of at most $T$ pairs $(j,c)$ with distinct indices $j\in[N]$ and bits $c\in\{0,1\}$. Matching \secref{sec:model}, $c=1$ marks a clean draw and $c=0$ marks an injection. The finite role set $S$ contains a clean role $a_j$ for each $j\in[N]$. It also contains an injection role $b_{u,j}$ for each prefix $u$ of length below $T$ and each $j\in[N]$ absent from $u$. Reading a history from left to right at prefix $u$, step $(j,1)$ contributes $a_j$ and step $(j,0)$ contributes $b_{u,j}$. Let $S(u)$ be the set of roles visited in $u$. For each admissible $(u,j)$, define $\sigma_{u,j}$ to fix $S(u)$ pointwise, map $a_j$ to $b_{u,j}$, and be undefined elsewhere, with group generator $g_{u,j}$. Figure~\ref{fig:pair} illustrates the environments defined on the quotient for $g\in G$ by
\[
 \mu_g=\frac1N\sum_{j=1}^N\delta_{[g,a_j]},\qquad
 f_g(x)=\ind\{x\in\{[g,b_{u,j}]\}_{u,j}\}.
\]
Here $f_g$ assigns label~$1$ to all injection roles in copy $g$, including unvisited branches, while $\mu_g$ is supported on negative clean roles.

\begin{lemma}\label{lem:triple}
The class $\{f_g:g\in G\}\cup\{0\}$ has VC dimension at most two.
\end{lemma}
\begin{proof}
Take three distinct points labeled~$1$ in some copy $g$, so all three are injection roles there. If two of them cannot occur in one history, no generator or inverse acts on both because each generator domain is one history's role set. Only the empty word acts on both. By \lemref{lem:group}, $g$ is the unique copy labeling both~$1$, forcing the third point to have label~$1$.

Otherwise, the three prefixes ending at those injections are comparable in prefix order. Order their roles chronologically as $s_1,s_2,s_3$, with $s_2=b_{u,j}$ and $s_3$ carrying index $k\ne j$ absent from $u$. Follow a single word from \lemref{lem:group} taking $s_2,s_3$ into any copy labeling both~$1$. Every letter preserves indices. Moving $s_2$ first requires $\sigma_{u,j}^{-1}$, whose domain contains no role of index $k$. Every letter therefore fixes $s_2$, holds $s_2$ in its fixed prefix, and fixes $s_1$ too. Both cases forbid two ones and one zero, and adjoining the zero function adds only $(0,0,0)$.
\end{proof}

\lead{Infinite reduction dimension}
\lemref{lem:triple} shows directly why finite reduction dimension in \defref{def:red} fails on $\F_2$. Fix $n\ge1$ and $T,N\ge n+3$, with clean points $x_j=[g,a_j]$ for $j\in[n]$. List any $S\subseteq[n]$ increasingly as an all-clean prefix $u_S$, append two injections $(n+1,0)$ and $(n+2,0)$, and constrain both resulting quotient points to label~$1$. By \lemref{lem:triple}, every consistent copy fixes $S(u_S)$ pointwise and forces label~$0$ on $x_j$ for $j\in S$. Applying the post-injection generator at $j\notin S$ realizes label~$1$ at $x_j$. Varying $S$ creates $2^n$ distinct version-space restrictions from two constraints, so $D_\ell(\F_2)=\infty$ for all $\ell\ge2$.

\subsection{Minimax lower bound on paired histories}\label{sec:amb}

Sample $g\in G$ uniformly and draw independent Bernoulli($r$) bits $C_1,\ldots,C_T$ with $r\in(0,1)$. When $C_t=1$, drawing from $\mu_g$ reveals a uniform index $j\in[N]$ to the environment. When $C_t=0$, draw an independent uniform $j\in[N]$. Before the first repeated index, inject $[g,b_{u,j}]$ at prefix $u$ and index $j$. After any repetition, use a fixed injection point while clean rounds still draw from $\mu_g$.

Fix a collision-free prefix $u$ and unused index $j$. In Figure~\ref{fig:pair}, the bijection $g\mapsto gg_{u,j}$ preserves the labeled prefix and identifies the negative clean point $[g,a_j]$ with the positive injection $[gg_{u,j},b_{u,j}]$. Fixing the learner's random tape preserves its past and current actions across the pair. Weighting by $(r,1-r)$, binary predictions pay at least $\min(r,1-r)$ and abstention pays $r$. Pairing two full lists of group elements before applying $(r,1-r)$ requires no posterior uniformity of $g$.

Let $B\le T$ count steps strictly before the first repeated index and $Z$ count abstentions among them. Because $T$ uniform draws from $[N]$ collide with probability at most $\binom{T}{2}/N$, summing over prefixes gives
\begin{equation}\label{eq:pairlower}
\begin{aligned}
 \E M_T&\ge\min(r,1-r)\E(B-Z),\qquad
 \E A_T\ge r\E Z,\\
 \E B&\ge T\left(1-\binom T2/N\right).
\end{aligned}
\end{equation}
Take the disjoint union over all $(T,N)$ with $N\ge T\ge1$, extending hypotheses by zero off their component, and adjoin one shattered two-point component. Points in distinct components cannot both be positive, so \lemref{lem:triple} gives $\VC(\F_2)=2$. Setting $r=1/2$ and sending $N\to\infty$ in \eqref{eq:pairlower} gives $R_T(\F_2)\ge T/2$, matching fair guessing.

Source bits and random indices can be sampled before play without reading learner actions. Adaptivity enters only because $[g,b_{u,j}]$ depends on the clean indices realized in $u$, whereas an oblivious schedule must fix injected points before play.

\section{Forest pairing dimension}\label{sec:forest}

\subsection{Minimax duality on multisets of trees}

A forest of depth $n$ and branching factor $m$ is a nonempty finite multiset of complete $m$-ary trees. Each tree fixes one target $f\in\F$ and one ordered pool $(s_1,\ldots,s_m)\in\X^m$, allowing repeated points. At a clean node, edge $j\in[m]$ emits $(s_j,f(s_j))$. At an injection node, all $m$ edges emit $(x,f(x))$ for a point $x\in\X$ chosen at that node. Distinct edges may carry distinct continuation subtrees even when emitting the same labeled pair.

Each root-to-leaf path contributes one occurrence per round $t\in[n]$, carrying a visible word $u=(X_1,Y_1,\ldots,X_{t-1},Y_{t-1},X_t)$, true label $Y_t$, and source bit $C_t$. Two occurrences form a valid pair if they share $u$, carry opposite labels, and include at least one clean occurrence. Occurrences are counted with multiplicity across trees and continuations.

\begin{definition}[Forest pairing dimension]\label{def:dim}
For an $a$-tree forest at $(n,m)$, let $P$ be the maximum number of disjoint valid pairs. Set $p_{n,m}=\sup P/(nam^n)$ and $p_n=\sup_{m\ge1} p_{n,m}$. With $m_n=16n^2$, define
\begin{align*}
 \D(\F)=\sup\big\{n\ge1:\ &\text{some forest at }(n,m_n)\\
 &\text{satisfies }4P\ge nam_n^n\big\},
\end{align*}
taking $\sup\varnothing=0$. Any forest satisfying $4P\ge nam_n^n$ is a witness at depth $n$.
\end{definition}

On a finite domain, testing for a depth-$n$ witness reduces to integer counts on a finite table. Attainment at $4P\ge nam_n^n$ is required, and witnessed depths need not form an interval. Using a multiset of trees reflects hidden-source uncertainty. Each tree commits to one target $f$ and one clean pool $(s_1,\ldots,s_m)$, while mixing across trees hides which $(f,\mu)$ pair is active.

\begin{lemma}\label{lem:dual}
For all integers $n,m\ge1$,
\[
 \frac{R_n}{n}=p_n,\qquad 0\le p_n-p_{n,m}\le\frac{n^2-1}{6m}.
\]
\end{lemma}
\begin{proof}
At word $u$, let $a_0,a_1$ count label-$0$ and label-$1$ occurrences and $c$ count clean occurrences. The three learner actions achieve minimum local cost $\min\{a_0,a_1,c\}$, matching the maximum number of disjoint valid pairs at $u$. Greedy matching pairs clean occurrences with opposite-label injections first and pairs remaining opposite-label clean occurrences next. Unmatched clean occurrences of both labels leave no injections, one remaining clean label exhausts the opposite label, and none remaining exhausts all clean occurrences.

Allowing the environment to read learner actions leaves $R_n$ unchanged. Against action-ignoring environments, replaying the visible prefix under the learner's private randomness produces marginal action probabilities at $u$ with identical expected loss. In the reverse direction, play any marginal action table using fresh per-round coins. An action-reading environment can simulate those past coins internally, preserving the joint law of inputs, source bits, and labels.

For finite-support clean laws, marginal learner tables form a compact product of action simplices. Deterministic environment plans touch finitely many words and define continuous affine costs, with randomized plans as mixtures. Below the minimax value, level sets have empty intersection. Compactness selects a finite subcollection, and finite minimax supplies a finite mixture exceeding that threshold. On countable $\X$, finite-support approximation in total variation shifts $n$-round risk by at most $n$ times the one-draw distance.

On size-$m$ uniform pools, rationalizing mixture weights and replicating trees matches the forest supremum. Repeated pool points sample uniform preimage indices internally, and injection nodes branch across $m$ edges to randomize continuations, giving value $np_{n,m}$.

Finally, draw an $m$-point pool independently from $\mu$ before play and sample uniform pool indices on clean rounds. Coupling to i.i.d.\ draws from $\mu$ is exact before the first repeated index. Round $t$ differs in cost by at most~$1$ and collides by round $t$ with probability at most $\binom{t}{2}/m$, whose average over $t\le n$ is $(n^2-1)/(6m)$.
\end{proof}

\subsection{Comparison with classical dimensions}

On a single point carrying both labels, round~$1$ reveals the target at cost $1/2$, giving $R_n=1/2$, $p_2=1/4$, and $\D=2$. Across all hypothesis classes,
\begin{equation}\label{eq:sandwich}
 \VC(\F)\le \D(\F)\le4\LD(\F).
\end{equation}
For the left bound, draw $d$ clean points uniformly from a shattered $d$-set under a uniform labeling. First visits incur conditional cost $1/2$, and expected distinct points equal $d(1-(1-1/d)^d)\ge d(1-e^{-1})$, giving $p_d\ge(1-e^{-1})/2>0.316$. Subtracting $(d^2-1)/(6m_d)<0.011$ via \lemref{lem:dual} leaves $p_{d,m_d}>1/4$, so $\D(\F)\ge d$. For the right bound, the Standard Optimal Algorithm makes at most $\LD(\F)$ mistakes without abstaining \citep{littlestone}, so $p_{n,m_n}\le R_n/n\le\LD(\F)/n<1/4$ for $n>4\LD(\F)$. Finite classes also satisfy $\D(\F)\le2\log_2|\F|$ (\appref{app:strategies}).

\subsection{Separation from reduction dimension}\label{sec:sep}

We prove \propref{prop:sep}. By \lemref{lem:dual}, any depth-$n$ witness satisfies $R_n/n\ge p_{n,m_n}\ge1/4$, so $R_n\le B$ for all $n$ implies $\D(\F)\le4B$.

Let $\X_{\mathrm{star}}$ comprise points $x_i$ for integers $i\ge1$ and points $z_S$ for finite subsets $S\subset\mathbb N_{>0}$. Define $\F_{\mathrm{star}}$ via positive sets $\varnothing$, singletons $\{u\}\subset\X_{\mathrm{star}}$, and pairs $\{x_i,z_S\}$ with $i\in S$. Every hypothesis labels at most two points~$1$, giving $\VC(\F_{\mathrm{star}})=2$. Predicting~$1$ on earlier seen positives and~$0$ elsewhere without abstaining makes at most two mistakes, so $R_T(\F_{\mathrm{star}})\le2$ and $\D(\F_{\mathrm{star}})\le8$. For any $n\ge1$ and $R\subseteq[n]$, conditioning on $A=\{(z_R,1)\}$ restricts $(\F_{\mathrm{star}}\cap A)|_{\{x_1,\ldots,x_n\}}$ to indicators of $\varnothing$ and $\{x_i\}$ for $i\in R$. Varying $R$ produces $2^n$ distinct projections from $|A|=1$, so $D_1(\F_{\mathrm{star}})=\infty$.

Extend hypotheses by~$0$ across disjoint domains to join $\F_{\mathrm{star}}$ with rational thresholds $x\mapsto\ind\{x\le q\}$ on $\mathbb Q\cap[0,1]$, forming $\F_{\mathrm{learn}}$, or with $\F_2$, forming $\F_{\mathrm{hard}}$. No function is positive on both components, preserving $\VC(\F_{\mathrm{learn}})=\VC(\F_{\mathrm{hard}})=2$, while both inherit $D_\ell=\infty$ for all $\ell\ge1$ from $\F_{\mathrm{star}}$. Binary search trees on $\mathbb Q\cap[0,1]$ and \eqref{eq:sandwich} on $\F_2$ give $\LD(\F_{\mathrm{learn}})=\LD(\F_{\mathrm{hard}})=\infty$.

Restricting to $\F_2$ forces $R_T(\F_{\mathrm{hard}})=T/2$ by \thref{th:negative}. On $\F_{\mathrm{learn}}$, run the zero predictor on $\X_{\mathrm{star}}$ and abstain on $\mathbb Q\cap[0,1]$ only strictly between the largest seen positive and smallest seen negative. Once one component reveals a positive label, predict~$0$ on the other component. Before then, $\X_{\mathrm{star}}$ adds at most two mistakes and zero clean abstentions. Conditional clean draws inside $\mathbb Q\cap[0,1]$ remain i.i.d., so the $i$-th such clean draw abstains with probability at most $2/i$ by exchangeability (\appref{app:examples}). Combining this $O(\log(1+T))$ upper bound with the threshold lower bound in \appref{app:examples} gives $R_T(\F_{\mathrm{learn}})=\Theta(\log(1+T))$.

\section{Equivalence with polynomial sublinear error}\label{sec:amp}

By \lemref{lem:dual}, having no witness at depth $k$ gives $R_k/k\le1/4+1/96<0.27$. Proving \thref{th:main} requires showing that any strict finite-horizon gap below $1/2$ implies a polynomial bound $O(T^{1-\gamma})$. Block restarts of a $k$-round strategy leave linear error, so we argue by contraposition. From any long game with positive per-round risk, we extract a $k$-round valid environment with per-round risk near $1/2$.

\subsection{Qualitative reduction from linear subsequences}

All clean rounds of the extracted game must share one fixed distribution, whereas direct conditioning on ambiguous prefixes alters the clean marginal across rounds.

\begin{lemma}\label{lem:qual}
If $\limsup_{n\to\infty}R_n/n>0$, then $R_k=k/2$ for every integer $k\ge1$.
\end{lemma}
\begin{proof}
Fix $k\ge1$ and take depths $n\to\infty$ admitting forests of pairing density at least $\epsilon>0$. Sample a uniform tree and path. Let $\GG_t$ record the chosen tree and edge indices through round $t$, and let $\HH_t$ record the visible labeled prefix. Put
\begin{align*}
 p_{t,i}&=\PP(Y_t=i\mid\HH_{t-1},X_t),\\
 E_t&=\ind\{C_t=1,\ p_{t,1-Y_t}\ge\tau\},\qquad \tau=\epsilon/2.
\end{align*}
Rounds with $E_t=1$ are candidate clean draws. Where $\min\{p_{t,0},p_{t,1}\}\ge\tau$, every clean draw qualifies. Elsewhere local Bayes cost is below $\tau$, leaving mean candidate density at least $\epsilon/2$.

\lead{Common clean distribution}
Fix $L\ge2$, pick $J\to\infty$ with $n/L^J\to\infty$, and drop the last $n\bmod L^J$ rounds, keeping candidate density $\rho\ge\epsilon/3$ for large $n$. Subdivide the prefix recursively into $L$ equal children for $J$ levels. For an interval $B$ starting after round $a(B)$, define $F_B$ relative to the tree's clean law $\mu$ by
\begin{equation}\label{eq:FB}
 F_B\,\mu=\E\left[\left.\frac1{|B|}\sum_{t\in B} E_t\delta_{X_t}
                       \right|\GG_{a(B)}\right].
\end{equation}
Here $0\le F_B\le1$ since $C_t=1$ precedes $X_t\sim\mu$. Pick a uniform level in $\{0,\ldots,J-1\}$ and a uniform parent $B$ independently of the path, with children $B_1,\ldots,B_L$ of length $h$ and densities $F_j=F_{B_j}$. Because $F_B$ is the conditional mean of $L^{-1}\sum_j F_j$, telescoping squares over levels gives
\begin{equation}\label{eq:energy}
 \E\frac1L\sum_{j=1}^L\int (F_j-F_B)^2\,d\mu\le \frac1J .
\end{equation}

\lead{Source-hiding marks}
Simulate $B_1,\ldots,B_L$ in order. At the end of $B_j$, mark at most one round $t\in B_j$ with $+$ or $-$, or skip $B_j$. Let $\II_t$ record $B$, earlier children's marked positions and signs, $\HH_{t-1}$, and $X_t$. With $q=\tau/8$, $u_i=\PP(E_t=1,Y_t=i\mid\II_t)$, and $v_i=\PP(Y_t=i\mid\II_t)$, set
\begin{equation}\label{eq:qualmarks}
 a_t^+=qE_t/h,\qquad
 a_t^-=\frac qh\sum_{i=0}^1
       \frac{u_i\ind\{Y_t=1-i\}}{\max\{v_{1-i},\tau/2\}}.
\end{equation}
Child weights sum to at most $q+2q/\tau<1$, with leftover mass meaning skip, and marks never alter the forest path. For each $i$, mean negative weight on label $1-i$ is at most $u_i$. A learner on the marked subsequence with fixed random tape reconstructs earlier outputs from $\II_t$, paying at least the conditional negative mass in expectation across predictions and abstentions.

Deficits between $\E[a_t^-\mid\II_t]$ and $\E[a_t^+\mid\II_t]$ require $p_{t,i}\ge\tau$ and $v_i<\tau/2$. Let $S$ list all $L$ marks. Since $B$ is independent of the path and earlier marks project from $S$, Pinsker's inequality and the chain rule give
\begin{align*}
 \sum_{t\in B}\E[(v_1-p_{t,1})^2\mid B]
 &\le \frac12\sum_{t\in B} I(S;Y_t\mid\HH_{t-1},X_t,B)\\
 &\le \tfrac12 L\log(2h+1).
\end{align*}
Scaling by $4q/(h\tau^2)$ sends total deficit to zero as $h\to\infty$. For output count $N$ and learner cost $Z$,
\begin{equation}\label{eq:qualcost}
 \E Z\ge qL\rho-o(1),\qquad \E N\le2qL\rho.
\end{equation}

\lead{Valid online realization}
Given $\GG_{a(B_j)}$, a $+$ mark and point follow submeasure $qF_j\mu$. Replace $qF_j\mu$ by $qF_B\mu$, rescale nonpositive mass proportionally, and retain conditional internal-record laws. Swapping kernels from $j=L$ down to $1$ shifts total variation by at most $qL/\sqrt{J}$ via \eqref{eq:energy}, perturbing \eqref{eq:qualcost} by $o(1)$ since $N,Z\le L$.

To run this modified law online, fix $f$ and $\nu=F_B\mu/\int F_B\,d\mu$ at the start of $B$, emitting no clean draws when $\int F_B\,d\mu=0$. At child $B_j$, commit to a clean draw with probability $q\int F_B\,d\mu$. On commitment, draw $X'\sim\nu$ and sample internal records given $(+,X')$. Otherwise sample the nonpositive kernel, injecting on $-$ and advancing internally on a skip, so every clean output follows $\nu$.

\lead{Segment-start accounting}
Restart a strategy of risk at most $R_k+\delta$ with fresh coins every $k$ outputs, padding any short final block with injections. Processing skips internally decides each segment start before its first clean draw, so each started segment has expected cost at most $R_k+\delta$, giving
\begin{equation}\label{eq:restart}
 \E Z\le (R_k+\delta)\E\lceil N/k\rceil
 \le (R_k+\delta)(1+\E N/k).
\end{equation}
Combining \eqref{eq:qualcost}--\eqref{eq:restart} with $\rho\ge\epsilon/3$ and taking $n\to\infty$, $L\to\infty$, and $\delta\downarrow0$ gives $R_k\ge k/2$.
\end{proof}

\subsection{Quantitative block extraction}

Restoring the clean law $\nu$ inside the original forest avoids total-variation kernel swaps and exposes the polynomial exponent directly.

\begin{lemma}\label{lem:quant}
Let $0<\eta<1/2$ and $k\ge1$. Set $L=2^{32}k$, $J=\lceil 2\log(3/(2\eta))\rceil$, and $h_0=\lceil 2^{44}/\eta^4\rceil$. Whenever $T\ge h_0 L^J$ and $R_T/T>\eta$, one has $R_k/k>0.27$.
\end{lemma}

\lead{Quantitative mechanism}
\appref{app:extract} subdivides the $T$-round forest into $J=O(\log(1/\eta))$ levels of $L$ children. Write $A_j$ for child $B_j$'s realized candidate fraction and $r=\int F_B\,d\mu$ for parent mass. Opening a parent gate with probability $r$ above a small floor preserves candidate mass while avoiding small denominators. Levelwise telescoping bounds relative-entropy shifts from $F_j$ to $F_B$, and prefix-sum estimates cap spikes in $A_j/r$. By the Donsker--Varadhan inequality, truncated candidate weights retain fraction $a>0.383$ of $q\nu$ with $\nu=F_B\mu/r$.

Where truncated candidate weights produce positive submeasure $M_j\le q\nu$, write $q\nu-M_j=d_j\mu$. Testing clean draws $x$ in $B_j$ with coin probability $(r/q)d_j(x)$ until first acceptance gives submeasure $(r/q)\E[N_*\mid\text{child start}]\,d_j\mu$ over $N_*$ tests. Rescaling that single accepted clean round restores $d_j\mu$ within $(2h+1)^L$ mark states, and opposite-label matching gives $R_k/k>0.27$.

\lead{Proof of \thref{th:main}}
A depth-$n$ witness forces $R_n\ge n/4$, so $R_T=o(T)$ implies $\D(\F)<\infty$. For the reverse direction with $D=\D(\F)<\infty$, set $k=D+1$ so $R_k/k<0.27$. Any $\eta\in(0,R_T/T)$ forces $T<h_0L^J$ by \lemref{lem:quant}. With $\beta=4+2\log L\le49+2\log k$,
\begin{align*}
 \log(h_0L^J)&\le\beta\log(1/\eta)+45\log2\\
 &\quad +(1+2\log(3/2))\log L \le\beta\log(5/\eta).
\end{align*}
Sending $\eta\uparrow R_T/T$ proves \eqref{eq:power}. Thus (1)~$\Rightarrow$~(4)~$\Rightarrow$~(2)~$\Rightarrow$~(3)~$\Rightarrow$~(1) via \lemref{lem:qual}, and $\D(\F)=\infty$ forces $R_T=T/2$. \appref{app:strategies} covers censored feedback. \hfill$\square$

\newpage
\appendix
\onecolumn
\section{Proof of the quantitative extraction lemma}\label{app:extract}

To prove \lemref{lem:quant}, retain the visible and hidden histories $(\HH_t,\GG_t)$ from \lemref{lem:qual} on a finite depth-$T$ forest of pairing density above $\eta$. Every conditional law below is a finite probability kernel, extended by any valid continuation off its support. Fix the constants
\begin{align}
 d_0&=1/2,\quad M_0=2^{14},\quad K=16,\quad c=2^{-8},\quad
 \zeta=2^{-10},\quad s_0=64,\quad \tau=\eta/4,\nonumber\\
 q&=c/(KM_0),\quad L=\lceil s_0k/q\rceil=2^{32}k,\quad
 J=\lceil d_0^{-1}\log(3/(2\eta))\rceil,\qquad
 h_0=\lceil 2^{44}/\eta^4\rceil ,\label{eq:parameters}
\end{align}
where $d_0$ bounds per-level relative entropy. We establish multiscale entropy bounds on the unmodified forest, define an offline marked subsequence, and realize its law online.

\subsection{Multiscale entropy bounds}

Set $E_t=\ind\{C_t=1,\ p_{t,1-Y_t}\ge\tau\}$ as in \lemref{lem:qual}, giving mean candidate density at least $\eta-\tau=3\eta/4$. Retain the first $\lfloor T/L^J\rfloor L^J$ rounds. Discarding the remainder drops at most $1/h_0\le\eta/24$ of the horizon, so mean candidate density $\rho$ on the retained prefix satisfies $\rho\ge2\eta/3$.

Divide the retained prefix across $J$ levels of equal $L$-way subdivisions. On any interval $B$, define
\[
 A_B=\frac1{|B|}\sum_{t\in B} E_t,\qquad
 r_B=\int F_B\,d\mu=\E[A_B\mid\GG_{a(B)}],
\]
with $F_B$ from \eqref{eq:FB}. The realized density $A_B$ depends on the full block trajectory, whereas the predicted submeasure $F_B\mu$ is determined at round $a(B)$. Sample a uniform level in $\{0,\ldots,J-1\}$, a uniform parent $B$ at that level, and an independent uniform child $j\in[L]$. Write $A_j=A_{B_j}$, $F_j=F_{B_j}$, $r=r_B$, and $h=|B_j|\ge h_0$. Unsubscripted expectations average over the forest and this independent interval choice.

Define two probability distributions on the forest augmented with a point $x\in\X$:
\begin{itemize}
\item under $\Pi$, reweight paths by $A_j/\rho$, pick a uniform candidate round in $B_j$, and set $x$ to its point,
\item under $\Lambda$, reweight paths by $r/\rho$ and draw $x\sim\nu=F_B\mu/r$ independently given $\GG_{a(B)}$.
\end{itemize}
Zero-weight paths receive probability zero. Project $\Pi$ and $\Lambda$ onto $(B,j,\GG_{a(B_j)},x)$ to obtain $\Pi_0$ and $\Lambda_0$. On this projection, $A_j$ cancels the uniform candidate denominator, giving likelihood ratio $d\Pi_0/d\Lambda_0=F_j(x)/F_B(x)$. Averaging $F_j$ over $j$ and $\GG_{a(B_j)}$ given $\GG_{a(B)}$ recovers $F_B$, so $\Pi_0$ is absolutely continuous with respect to $\Lambda_0$.

\begin{lemma}\label{lem:entropy}
The projections $\Pi_0,\Lambda_0$ and path law $\Pi$ satisfy
\[
 \KL(\Pi_0\Vert\Lambda_0)
 =\rho^{-1}\E\int F_j\log(F_j/F_B)\,d\mu\le d_0,\qquad
 \E_\Pi\log(A_j/A_B)\le d_0.
\]
\end{lemma}
\begin{proof}
Set $\varphi(u)=u\log u$ with $\varphi(0)=0$. Conditioning the cross term $F_j\log F_B$ on $\GG_{a(B)}$ fixes $\mu$ and rewrites $\E\int F_j\log(F_j/F_B)\,d\mu$ as $\E\int(\varphi(F_j)-\varphi(F_B))\,d\mu$. Pathwise averaging over $j\in[L]$ gives $L^{-1}\sum_j A_j=A_B$ and rewrites the second numerator as $\E(\varphi(A_j)-\varphi(A_B))$. Averaging over the $J$ levels telescopes both differences. Terminal values lie in $[0,1]$, where $\varphi\le0$, and root expectations are at least $\varphi(\rho)$ by Jensen's inequality. Dividing by $J\rho$ and using $\log(1/\rho)/J\le d_0$ proves both bounds.
\end{proof}

\subsection{Realized-density cap via prefix sums}

Prefix sums of realized child densities link $A_j$ to $r$ within the projection $(B,j,\GG_{a(B_j)})$. Define
\[
 S_i=\frac1L\sum_{v\le i} A_v,\quad S_0=0,\qquad
 z=\frac{M_0}L,\qquad W=z+\frac{S_{j-1}}r .
\]
Note that $S_L=A_B$. Conditioned on the parent and forest path under $\Pi$, child index $j$ has probability $(S_j-S_{j-1})/A_B$. Bounding the Riemann sum of $-\log u$ by its integral gives
\[
 \E_\Pi\log(A_B/S_j)\le\int_0^1(-\log u)\,du=1.
\]
Multiplying $\min\{A_j/r,M_0\}$ by $S_j/A_j=1/L+S_{j-1}/A_j$ and bounding each branch separately shows that, on the support of $\Pi$,
\[
 \min\{A_j/r,M_0\}\le(A_j/S_j)W .
\]

Write $\alpha_i=\E A_i/(L\rho)$ for the marginal probability of child $i$ under $\Pi$, and put $u_j=\sum_{i<j}\alpha_i$. Under $\Lambda_0$, index $j$ is uniform, and the reweighting $r/\rho$ gives $\E_{\Lambda_0}[W\mid j]=z+u_j$ because all $A_i$ vanish almost surely when $r=0$. Applying $\E_P\log W\le\KL(P\Vert Q)+\log\E_Q W$ conditionally on $j$ and using the $\KL$ chain rule gives
\begin{align*}
 \E_\Pi\log W
 &\le d_0+\sum_j\alpha_j\log(z+u_j)\\
 &\le d_0+\int_0^1\log(z+u)\,du
 \le d_0-1+0.001 ,
\end{align*}
using left-endpoint monotonicity and $z\le2^{-18}$. Adding these three logarithmic bounds to \lemref{lem:entropy} gives
$\E_\Pi\log\min\{A_j/r,M_0\}\le 2d_0+0.001$.
Let $p=\Pi(A_j>M_0r)$. Because $\E_\Pi[r/A_j]\le1$, Jensen's inequality on $\{A_j\le M_0r\}$ gives
\[
 p(\log M_0-1)\le p\log M_0+(1-p)\log(1-p)
 \le \E_\Pi\log\min\{A_j/r,M_0\},
\]
which implies
\begin{equation}\label{eq:cap}
 \rho^{-1}\E(A_j-M_0r)_+\le p\le \frac{2d_0+0.001}{\log M_0-1}.
\end{equation}

\subsection{Candidate mass selection}

At the start of parent $B$, toss a fresh coin to open a gate $G$ with probability $r\ind\{r\ge\zeta\rho\}$, so $w=\PP(G)\ge(1-\zeta)\rho$. Write $\E_*$ for expectation conditioned on $G$, and set $\nu=F_B\mu/r$ on $G$. Process children $B_1,\ldots,B_L$ sequentially, using the uniform index $j$ only for averaged bounds. Let $\mathcal K_j$ record $\GG_{a(B_j)}$, $B$, $G$, and all marks from $B_1,\ldots,B_{j-1}$. Conditioned on $\GG_{a(B_j)}$, neither $G$ nor earlier marks alter future forest transitions.

Set $b_0=\lceil3/(\zeta\eta)\rceil$. Let $H_j$ mean that $B_j$ contains at least $b_0$ clean rounds, and set $\pi_j=\PP(H_j\mid\GG_{a(B_j)},B,j)$. Define $U_j=\ind\{r\ge\zeta\rho,\ \pi_j\ge8q\}$ on all paths regardless of $G$. With $D_j=\min\{1,M_0r/A_j\}$ and $D_j=1$ at $A_j=0$, define $F'_j\le F_j$ by
\[
 F'_j\mu=\E\left[\left.\frac{D_j}{h}\sum_{t\in B_j}E_t\delta_{X_t}
                     \right|\GG_{a(B_j)},B,j\right].
\]
On $G$, assign preliminary positive weights, taking $0/0=0$, by
\begin{equation}\label{eq:prelim}
 \bar a_t^+=U_j\frac{q}{hr}D_j E_t\min\{K,F_B(X_t)/F'_j(X_t)\},
\end{equation}
and set $\bar a_t^+=0$ off $G$. Within any child $B_j$, $\sum_{t\in B_j}\bar a_t^+\le qKM_0=c$. Conditioned on $\mathcal K_j$ on $G$, preliminary positive selections follow submeasure
\[
 M_j=q\sigma_j\nu,\qquad \sigma_j(x)=U_j\min\{1,K F'_j(x)/F_B(x)\},
\]
with $\sigma_j(x)=0$ at $F_B(x)=0$. Viewed on $(\GG_{a(B_j)},B,j,x)$, $\sigma_j$ does not depend on $G$.

Put $P_+=\E_*\sum_{t\in B}\bar a_t^+$ and $a=P_+/(qL)$, so gate reweighting gives $\E_{\Lambda_0}\sigma_j=wa/\rho\le a$. We claim
\begin{equation}\label{eq:ret}
 \E_{\Pi_0}(1-\sigma_j)\le e_0:=
 \frac{2d_0+0.001}{\log M_0-1}+\zeta+8qM_0+
 \frac{b_0}{h_0\rho}+\frac1{4K}.
\end{equation}
Truncating $F_j$ to $F'_j$ costs at most the first term by \eqref{eq:cap}. Parents with $r<\zeta\rho$ add at most $\zeta$ after averaging over children. Splitting on $H_j$ bounds the integral of $F'_j\mu$ when $\pi_j<8q$ by $8qM_0r+b_0/h$. On $\{r\ge\zeta\rho,\ \pi_j\ge8q\}$, integrating $y(1-Ky)_+\le1/(4K)$ at $y=F'_j/F_B$ against $F_B\mu/\rho$ gives $1/(4K)$, proving \eqref{eq:ret}.

Applying the Donsker--Varadhan inequality to $\exp(\lambda\sigma_j)$ and convexity of $u\mapsto e^{\lambda u}$ on $[0,1]$ gives, for every $\lambda>0$,
\begin{equation}\label{eq:ret2}
 a\ge\E_{\Lambda_0}\sigma_j\ge
 \frac{\exp(\lambda(1-e_0)-d_0)-1}{\exp(\lambda)-1}.
\end{equation}
Under \eqref{eq:parameters}, $b_0/(h_0\rho)\le 12\eta^2/(2^{44}\zeta)<10^{-4}$ and $e_0<0.134$, so $\lambda=9/4$ gives $a>0.383$.

\subsection{Clean-law completion by first acceptance}

\begin{lemma}\label{lem:fill}
On $G$, adding at most $1/4$ of positive weight on one clean round of $B_j$ completes the positive submeasure given $\mathcal K_j$ to $U_jq\nu$.
\end{lemma}
\begin{proof}
Nothing is needed when $U_j=0$. When $U_j=1$, write $q\nu-M_j=d_j\mu$, with $0\le d_j\le q/r$ and $D_*=\int d_j\,d\mu\le q$. If $D_*=0$, no weight is added. For $D_*>0$, test each clean draw $x$ in $B_j$ with an independent coin of probability $(r/q)d_j(x)$. Stop after the first acceptance without altering the forest path. Let $N_*$ count tested clean draws and $p_*$ denote the conditional probability given $\mathcal K_j$ of at least one acceptance.

Whether a clean round is tested is fixed before drawing its point from $\mu$, so the first accepted point lies in $A\subseteq\X$ with conditional probability
\[
       (r/q)\E[N_*\mid\mathcal K_j]\int_A d_j\,d\mu .
\]
Taking $A=\X$ gives $p_*=(r/q)D_*\E[N_*\mid\mathcal K_j]$. On $H_j$ without acceptance, $N_*\ge b_0$, so
\[
 p_*\ge(r/q)D_* b_0(\pi_j-p_*),\qquad
 p_*\ge\frac{\pi_j D_*}{q/(rb_0)+D_*}\ge4D_* ,
\]
since $rb_0\ge1$, $\pi_j\ge8q$, and $D_*\le q$. Placing weight $D_*/p_*\le1/4$ on the first accepted clean round adds conditional submeasure $d_j\mu$.
\end{proof}

Filled positions may fall outside $\{E_t=1\}$ and contribute zero to our cost lower bound. They equalize the clean marginal to $\nu$ while keeping every output indexed by a round of $B_j$.

\subsection{Opposite-label mass matching}

For $t\in B_j$, let $\II_t$ collect $(B,G,\text{earlier marks},\HH_{t-1},X_t)$, where each mark records a round index and sign or a skip. Working in the augmented forest prior to conditioning on $G$, set
\[
 u_{t,i}=\E[\bar a_t^+\ind\{Y_t=i\}\mid\II_t],\quad
 v_{t,i}=\PP(Y_t=i\mid\II_t),\quad
 a_t^-=\sum_{i=0}^1\frac{u_{t,i}\ind\{Y_t=1-i\}}{\max\{v_{t,1-i},\tau/2\}}.
\]
Only preliminary positive mass enters $u_t=u_{t,0}+u_{t,1}$, and children with $U_j=0$ can acquire negative weight because $U_j$ is hidden from $\II_t$. Accumulate $V=\sum_{t\in B_j}a_t^-$ chronologically with strict prefix sums $V_{<t}$, and cap negative weights at $\bar a_t^-=\min\{a_t^-,(1/2-V_{<t})_+\}$. At the end of $B_j$, sample at most one mark from the combined positive and capped negative weights. Total weight in $B_j$ is at most $c+1/4+1/2<1$, assigning residual mass to a skip and forcing skips off $G$.

\lead{Information deficit}
For fixed $B$, the record $S$ of $G$ and all $L$ child marks has entropy at most $\log 2+L\log(2h+1)\le2L\log(3h)$, so the chain rule gives
\[
 \sum_{t\in B}\E[\KL(v_t\Vert p_t)\mid B]
 \le\sum_{t\in B}I(S;Y_t\mid\HH_{t-1},X_t,B)\le2L\log(3h).
\]
Conditional mean negative weight satisfies $\E[a_t^-\mid\II_t]\le u_t$, with strict inequality only when $p_{t,i}\ge\tau$ and $v_{t,i}<\tau/2$ for some $i$. Because $x\log(x/y)-x+y\ge(1-\log 2)y/2$ for $0\le x\le y/2$ and the other coordinate is nonnegative, any deficit round satisfies $\KL(v_t\Vert p_t)\ge\tau/8$. Equation~\eqref{eq:prelim} gives $u_t\le 3Kq/(\zeta h\eta)$. Multiplying the $\KL$ sum by $(3Kq/(\zeta h\eta))(8/\tau)$, dividing by $w\ge\eta/4$, and using monotonicity of $\log(3h)/h$ for $h\ge h_0$ gives
\[
 0\le D_0:=\E_*\sum_{t\in B}(\bar a_t^+-a_t^-)
 \le\frac{768KqL\log(3h_0)}{\zeta\eta^3 h_0}
 \le \delta qL,\qquad\delta=10^{-4},
\]
since $\eta\log(3h_0)\le20$ under \eqref{eq:parameters}.

\lead{Truncation loss}
Because $a_t^-\le2u_t/\tau\le1/8$, truncation occurs only once $V_{<t}\ge3/8$, an $\II_t$-measurable event. Hence
\begin{align*}
 \E_*(V-1/2)_+
 &\le\E_*\sum_{t\in B_j}\ind\{V_{<t}\ge3/8\}a_t^-\\
 &\le\E_*\sum_{t\in B_j}\ind\{V_{<t}\ge3/8\}\bar a_t^+
 \le c\PP(V\ge3/8\mid G)\le(8c/3)\E_* V ,
\end{align*}
so $P_-=\E_*\sum_{t\in B}\bar a_t^-$ satisfies $(1-8c/3)(P_+-D_0)\le P_-\le P_+$.

\subsection{Online realization of the marked process}

Condition on $G$ and emit one labeled point per non-skip mark. With the learner's random tape fixed, $\II_t$ determines its action whenever round $t$ is emitted, including after fill outputs. Conditional negative weight on label $1-i$ never exceeds conditional preliminary positive weight on label $i$. Every action therefore pays at least the conditional negative weight in expectation, and fill outputs add nonnegative cost. By \lemref{lem:fill}, total cost $Z$ and output count $N$ satisfy
\[
 \E_*Z\ge P_-\ge(1-8c/3)(a-\delta)qL,\qquad
 \E_*N\le qL+P_-\le(1+a)qL.
\]

To run this law online, draw the initial record given $G$ to fix $(f,\nu)$. At the start of $B_j$, commit to a clean round with probability $U_jq$. On commitment, draw $X'\sim\nu$ independently, reveal $(X',f(X'))$, and sample internal child records given $(+,X')$. Otherwise sample the nonpositive child kernel, emitting an injection on $-$ and updating internal state on a skip. \lemref{lem:fill} guarantees equality in law, with all choices ignoring learner actions.

Applying \eqref{eq:restart} across $k$-output segments with $qL=s_0k$ and sending learner suboptimality to zero gives
\[
 \frac{R_k}{k}\ge\frac{(1-8c/3)(a-\delta)}{1+a+1/s_0}>0.27.
\]
Monotonicity in $a$ and $a>0.383$ from \eqref{eq:ret2} give the strict bound, proving \lemref{lem:quant}.

\section{Algorithmic reductions on finite domains}\label{app:strategies}

\subsection{Linear programming on finite labeling tables}

Consider a binary labeling table with $s$ distinct rows and $u$ columns. Track the subset of rows consistent with all observed labels. When consistent rows split in positive fractions $(a_0,a_1)$ at a new point, predict randomly so true label $i$ errs with probability at most $-\tfrac12\log_2 a_i$. Such a distribution exists because $a_0a_1\le1/4$ implies $-\tfrac12\log_2(a_0a_1)\ge1$. When consistent rows agree, predict their unanimous label. Telescoping conditional errors bounds expected mistakes along every path by $\tfrac12\log_2 s$ without abstaining, forcing $n\le2\log_2 s$ at any witnessed depth $n$.

For fixed $(n,m)$, a rational linear program computes $np_{n,m}$ and an optimal marginal learner. Assign one action distribution $\pi_{h,x}$ on $\{0,1,\bot\}$ to each labeled prefix $h$ of length below $n$ and point $x$, shared across targets and pools. Enumerate pool histograms $\mu$ with denominator $m$. For each $(f,\mu)$ and $f$-consistent prefix $h$, set $h_x=h\Vert(x,f(x))$ and $V_{f,\mu}(h)=0$ at length $n$. Impose the Bellman inequalities
\begin{align*}
 V_{f,\mu}(h)&\ge\pi_{h,x}(1-f(x))+V_{f,\mu}(h_x) &&(x\in\X),\\
 V_{f,\mu}(h)&\ge\sum_x\mu(x)\big[\pi_{h,x}(1-f(x))+\pi_{h,x}(\bot)+V_{f,\mu}(h_x)\big],
\end{align*}
and minimize $\max_{f,\mu}V_{f,\mu}(\varnothing)$. The first constraint allows arbitrary injections, and the second models committed clean draws. Backward induction and \lemref{lem:dual} equate the optimum to $np_{n,m}$. Because this finite rational matrix game has rational extreme equilibria, even $np_{n,m}=n/4$ produces an integer-count forest witness via rational replication.

To compute $\D(\F)$, test depths $n$ downward from $\lfloor2\log_2 s\rfloor$ at $m=16n^2$, returning the first witnessed depth or~$0$ if none exists. Rational linear programming solves each depth in time polynomial in
\[
 s,\qquad (u+1)^{n+1},\qquad \binom{u+m-1}m,\qquad \log(m+1),
\]
requiring $N^{O(\log^2(2s))}$ total time for table bit-length $N\ge2$. For horizon-$T$ learning within additive risk $\epsilon>0$ against arbitrary clean laws, solve at $n=T$ and $m=\max\{1,\lceil T^3/(6\epsilon)\rceil\}$ and play $\pi_{h,x}$ with fresh coins. The pool-collision coupling of \lemref{lem:dual} bounds worst-case risk by $R_T+\epsilon$ without estimating $\mu$, although runtime grows rapidly with $T$.

\lead{Restricted-game solver on small tables}
Our Python verification script solves restricted rational matrix games by iterative best response. From an equilibrium of the active game, pointwise minimization against the environment mixture gives a lower bound. Dynamic-programming maximization over targets, pools, and source choices against the learner mixture gives an upper bound. Any strictly improving best response enters the active set. Finiteness of pure grid plans and tie-fixed learner responses guarantees termination once the bounds meet or separate from $n/4$, without polynomial runtime guarantees on large tables.

\subsection{Reduction to censored feedback}

Under full feedback, rounding a marginal learner to its highest-probability action at each $(h,x)$ with fixed tie-breaking multiplies pointwise expected cost by at most~$3$. Because an adaptive environment facing this deterministic learner can reconstruct its actions from the visible prefix, comparing against action-ignoring environments bounds adaptive cost by $3R_T$.

Under censored feedback, where $Y_t$ is hidden whenever $\widehat Y_t=\bot$, fix $1\le m\le T/2$ and a deterministic full-feedback learner of $m$-round risk at most $B_m=3R_m+1$. Track its state along a sampled subsequence of at most $m$ rounds. Before $m$ rounds are sampled, query its recommendation at $X_t$ and toss an independent coin of probability $m/(2T)$. On unsampled rounds, play the recommendation without updating state. On sampled rounds, replace $\bot$ by a binary prediction to observe $Y_t$ and advance the state. Play arbitrarily after $m$ sampled rounds.

Tossing the independent sampling coin before $X_t$ is generated ensures that clean commitments on sampled rounds precede fresh draws from $\mu$. Padding short runs with injections presents a valid $m$-round environment to the internal learner. Pre-exhaustion recommendations cost $(2T/m)$ times their expected sampled cost, forced predictions add at most $m/2$ expected mistakes, and a binomial tail bounds post-exhaustion rounds via
\[
 R_T^{\mathrm{cens}}\le\frac{2T}{m}B_m+\frac m2+Te^{-m/6}.
\]
When $R_m=O(m^{1-\gamma})$ for $\gamma\in(0,1]$, setting $m=\Theta(T^{1/(1+\gamma)})$ gives $R_T^{\mathrm{cens}}=O(T^{1/(1+\gamma)})$. Full feedback also simulates censored feedback, so both protocols share the same learnable classes, though their optimal exponents may differ.

\lead{Pathwise mistake bounds}
Suppose a full-feedback or censored-feedback learner achieves expected total cost at most $B>0$. Switching permanently to $\bot$ after mistake $\lceil\sqrt{TB}\rceil$ caps pathwise mistakes and adds at most $\sqrt{TB}$ expected clean abstentions by Markov's inequality, while $B=0$ needs no change. Doubling horizons $1,2,4,\ldots$ removes prior knowledge of $T$ for polynomial rates $O(T^{1-\gamma})$.

\section{Minimax rates on prefix trees}\label{app:examples}

\subsection{Weighted laminar predictor at VC dimension one}

For every class $\F$ with $\VC(\F)\le1$ and parameter $m\ge2$, we construct a deterministic learner satisfying
\begin{equation}\label{eq:lam}
 M_T\le \frac{2T}{m\log(5/4)},\qquad
 \E A_T=O(m+\log(1+T)).
\end{equation}
For each labeled observation $z=(x,y)$, define its disagreement set $D_z=\{g\in\F:g(x)\ne y\}$. Across observations from a target $f\in\F$, the sets $D_z$ form a laminar family, meaning any two are nested or disjoint. Crossing sets $D_{z_1},D_{z_2}$ would shatter $\{x_1,x_2\}$ via $D_{z_1}\cap D_{z_2}$, $D_{z_1}\setminus D_{z_2}$, $D_{z_2}\setminus D_{z_1}$, and $\{f\}$.

Maintain all distinct maximal nonempty sets $D_z$ seen so far as active roots with positive weights, initially empty. At the start of round $t$, multiply every root weight by $e^{1/m}$ and cap at $m$. If all consistent hypotheses agree at $X_t$, predict their common label. Otherwise, every active root assigns one unanimous label to $X_t$. Two hypotheses in root $D_{(x',y')}$ disagreeing at $X_t$, combined with two consistent hypotheses disagreeing at $X_t$, would shatter $\{x',X_t\}$. Summing active root weights to $W$, abstain when $W<4m$ and otherwise take the weighted majority vote across roots with fixed tie-breaking.

Upon observing $Y_t$, ignore $D_{(X_t,Y_t)}$ if empty. When $D_{(X_t,Y_t)}$ lies inside an existing root, add~$1$ to that root's weight and cap at $m$. Otherwise replace all roots contained in $D_{(X_t,Y_t)}$ by $D_{(X_t,Y_t)}$, setting its weight to their sum plus~$1$ capped at $m$.

\lead{Mistake bound}
Track the potential $\Phi=\log(1+W/m)$. Multiplicative growth adds at most $1/m$ to $\Phi$, and unit insertion adds at most $1/m$. On a mistake, $W\ge4m$ and $D_{(X_t,Y_t)}$ contains every root that voted wrongly, of combined weight at least $W/2$. Merging and capping those roots at $m$ before unit insertion drops $\Phi$ by at least $\log(5/4)$ since $(m+W)/(2m+W/2)\ge5/4$ for $W\ge4m$, proving the mistake bound in \eqref{eq:lam}.

\lead{Clean-abstention bound}
Set $D(x)=\{g\in\F:g(x)\ne f(x)\}$. Suppose clean draw $i$ arrives and abstains, so $W<4m$, and set $n=\lfloor i/2\rfloor$. At most three roots carry weight $m$. Any root reaching $m$ stays at $m$ under growth and merging, so unsaturated roots have never been capped. Because contributions from the first $n$ clean draws have grown by at least $e^{(i-n)/m}$, unsaturated roots hold at most $4me^{-(i-n)/m}$ nonempty contributions from those draws.

For each nonempty root $R=D(x')$, set $C(R)=\{x\in\X:\varnothing\ne D(x)\subseteq R\}$. Together with $\{x:D(x)=\varnothing\}$, these sets form a fixed laminar family on $\X$. At most four members cover all but $4me^{-(i-n)/m}$ of the first $n$ clean draws while omitting draw $i$, whose label is still undetermined.

On any finite index multiset with a laminar family, suppose deleting at most $k$ sets avoiding an index leaves at most $r$ indices. Then at most $2^k r$ indices qualify. Embed the laminar family in a binary tree with singletons as leaves, and let $B$ denote the qualifying leaves. Descending at each fork to a child holding at least half of the remaining leaves of $B$ reaches some leaf $v\in B$. Enlarge $v$'s $k$ avoiding sets to maximal off-path sibling subtrees. Deleting those $k$ sibling subtrees from top to bottom halves the surviving leaves of $B$ at most $k$ times, leaving $|B|/2^k\le r$.

Applying $k=4$ to clean draws $\{1,\ldots,n,i\}$ on an i.i.d.\ clean tape bounds, by exchangeability, the probability that clean draw $i$ arrives and abstains by
\[
 \min\left\{1,\ \frac{16(1+4m e^{-i/(2m)})}{n+1}\right\}.
\]
No conditioning on injections or total clean count is needed. Summing the first $m$ terms by~$1$, the $(n+1)^{-1}$ terms harmonically, and the exponential tail via $m/i\le1$ proves \eqref{eq:lam}. Choosing $m=\max\{2,\lceil\sqrt T\rceil\}$ gives $O(\sqrt T)$ cost.

\subsection{Square-root rate on disjoint prefix trees}

On the tree of all nonempty finite strings of positive integers, take as positive sets the nonempty prefixes of any finite string, with the empty string giving $\varnothing$. Incomparable strings cannot both be positive, and positivity propagates to prefixes, giving VC dimension~$1$. Taking $d$ disjoint copies defines $\mathcal P_d$ with $\VC(\mathcal P_d)=d$. We verify
\begin{equation}\label{eq:paths}
 R_T(\mathcal P_d)=\Theta(\min\{T,\sqrt{dT}\}).
\end{equation}

For the upper bound, run \eqref{eq:lam} within each copy across doubling visit epochs $1,2,4,\ldots$, setting $m$ to the square root of the epoch length. Sampling a clean draw's copy label before its within-copy point starts every epoch before its first clean draw, presenting a valid environment after padding unfinished epochs with injections. With $N_r$ visits to copy $r$, summing $2^{j/2}\PP(N_r\ge2^j)$ bounds copy-$r$ cost by $C'\E\sqrt{N_r}$. Summing over $r\in[d]$ via Cauchy--Schwarz and capping at $T/2$ by fair guessing gives $O(\min\{T,\sqrt{dT}\})$.

For the lower bound, we adapt the hidden clean-block construction of \citet{edelman,blanchard} to $\mathcal P_d$. For $T\ge16d$, set $m=L=\lfloor\sqrt{T/d}\rfloor$. In each copy, pick a uniform $L$-step path among the first $m$ children at each level from the empty root. Block $j\in[L]$ draws $dm$ i.i.d.\ uniform points across the $dm$ level-$j$ children of the level-$(j-1)$ path nodes. Pick a uniform block $J\in[L]$ as the sole uniform clean law $\mu$, pre-sampling all other blocks and padding as oblivious injections. Given the $d$ paths, the labeled sequence is independent of $J$.

Within each block and copy, expose distinct candidate visits in order. Given the parent node, the positive child is uniform among the $m$ candidates independently of visit order and earlier blocks. Before a positive appears, each of the first $\lfloor m/2\rfloor$ distinct visits leaves at least two candidates, costing at least $1/m$ on predictions and $1/L$ on abstention. Each candidate appears with probability $1-(1-1/(dm))^{dm}\ge1-e^{-1}$. Among $r$ distinct visits, at least $r/3$ lie in the first $\lfloor m/2\rfloor$, each preceding or hitting the positive child with probability at least $1/2$. Summing over $d$ copies and $L$ blocks gives $\Omega(\sqrt{dT})$, and $T<16d$ uses $\min\{d,T\}$ shattered roots to prove \eqref{eq:paths} and \thref{th:negative}.

\subsection{Nested classes sharing identical dimensions}

Combining $R_n(\mathcal P_d)\le C'\sqrt{dn}$ with $R_n\ge n/4$ at witnessed depths gives
\[
 d\le D_d:=\D(\mathcal P_d)\le C_2 d,\qquad C_2=16(C')^2 .
\]
Because witnessed depths are bounded integers, $\mathcal P_d$ attains a witness at depth $D_d$. Let $\mathcal G_d\subset\mathcal P_d$ keep the finitely many hypotheses in one depth-$D_d$ witness plus $2^d$ hypotheses shattering $d$ roots. Monotonicity gives $\VC(\mathcal G_d)=d$ and $\D(\mathcal G_d)=D_d$, while finiteness gives $R_T(\mathcal G_d)=\Theta_d(1)$ by \appref{app:strategies}.

Pick an unused level-$1$ child in copy~$1$. Adjoin all finite initial prefixes along one infinite ray below it, with empty paths on copies $2,\ldots,d$, to form $\mathcal H_d$. Then $\mathcal G_d\subset\mathcal H_d\subset\mathcal P_d$, preserving $(\VC,\D)$. Outside the ray, memorization costs $O_d(1)$ mistakes. Along the ray, abstaining only at undetermined threshold points requires a new positive or negative record among clean ray draws. By exchangeability of a preassigned clean ray stream, the $i$-th clean ray draw abstains with probability at most $2/i$, giving $R_T(\mathcal H_d)=O_d(\log(1+T))$.

For the lower bound on $\mathcal H_d$, draw uniformly from the first $m$ ray points under a uniform cut among $m+1$ thresholds. When $i$ draws leave $k$ consecutive equiprobable cuts, minimum per-round expected cost is $\lfloor k^2/4\rfloor/(mk)$. Coupling to $i$ continuous Uniform$(0,1)$ draws and a Uniform$(0,1)$ cut sends $k/m$ almost surely to the active gap length. Its expected left and right half-lengths each equal $\int_0^1\int_0^x(1-u)^i\,du\,dx=1/(i+2)$. Bounded convergence sends round-$(i+1)$ cost to $1/(2(i+2))$ as $m\to\infty$, summing over $i<T$ to $\Omega(\log(1+T))$.

Thus $\mathcal G_d\subset\mathcal H_d\subset\mathcal P_d$ achieve $\Theta_d(1)$, $\Theta_d(\log(1+T))$, and $\Theta(\min\{T,\sqrt{dT}\})$ risks at identical $(\VC,\D)$, proving \propref{prop:rates}. Setting $d=\lfloor D/C_2\rfloor$ in \eqref{eq:paths} for $D\ge2C_2$ together with \thref{th:main} proves \eqref{eq:gap}.

\section{Borel measurable strategies}\label{app:borel}

Let $\X$ be a standard Borel space and assume every $f\in\F$ is Borel measurable. Restrict learners and environments to Borel probability kernels, writing $R_n^{\mathrm{Bor}}(\F)$ for the resulting minimax risk. Modifying the forest pairing dimension over finite Borel partitions extends \thref{th:main} without uncountable pointwise selection.

For each round $t\in[n]$, fix a finite Borel partition $\chi_t$ of visible length-$t$ words $((X_s,Y_s)_{s<t},X_t)$. Relax forest matching in \secref{sec:forest} to pair round-$t$ occurrences lying in the same $\chi_t$-cell with opposite labels and at least one clean bit. Write $p_{n,m}(\chi)$ for the resulting supremum density. Depth $n$ is Borel-witnessed if every family $\chi=(\chi_1,\ldots,\chi_n)$ admits a finite forest at $m=16n^2$ attaining density at least $1/4$. Define $D^{\mathrm{Bor}}(\F)$ as the supremum of Borel-witnessed depths, with $\sup\varnothing=0$.

For fixed $\chi$, let $R_n(\chi)$ denote the minimax risk of memoryless cell-measurable action tables played with fresh per-round coins. Action-reading environments can simulate those past coins internally. Against action-ignoring environments, integrating out a Borel learner's private randomness gives Borel marginal action kernels. Quantizing those kernels uniformly within $\delta$ in total variation onto a finite partition $\chi$ adds at most $n\delta$ cost, so $R_n^{\mathrm{Bor}}=\inf_\chi R_n(\chi)$.

With $\chi$ fixed, cell-level learner tables form a finite-dimensional compact product of simplices. Finite-support trees extend to Borel kernels off finite histories, and fixed pools and seeds induce finitely many index paths, so compactness and finite minimax apply as in \lemref{lem:dual}. Pre-sample an $m$-point i.i.d.\ pool from any Borel clean law $\mu$ and couple uniform pool indices to $\mu$. All cells $\chi_t$ agree before the first index collision, giving
\[
 0\le \frac{R_n(\chi)}{n}-p_{n,m}(\chi)\le\frac{n^2-1}{6m}.
\]
Failure at depth $k$ therefore gives $R_k^{\mathrm{Bor}}/k\le1/4+1/96<0.27$, while a Borel witness gives $R_k^{\mathrm{Bor}}/k\ge1/4$.

\lead{Short-history encoding}
Given a length-$k$ partition family $\chi$, order subsets $I\subseteq[t-1]$ with $|I|<k$ chronologically and encode each round-$t$ input by
\[
 W_t=\left(\chi_{|I|+1}\big((X_s,Y_s)_{s\in I},X_t\big):
                  I\subseteq[t-1],\ |I|<k\right).
\]
Form a length-$T$ Borel partition from $((W_s,Y_s)_{s<t},W_t)$. Whenever $R_T^{\mathrm{Bor}}/T>\eta$, a sufficiently large finite pool produces a depth-$T$ forest of grouped density above $\eta$. Run the extraction proofs of \lemref{lem:qual} and \lemref{lem:quant} with $((W_s,Y_s)_{s<t},W_t)$ as the visible record while keeping actual points $X_t\in\X$ in $\GG_t$ for all clean densities $F_B\mu$ and first-acceptance kernels.

Local Bayes costs, mutual-information bounds, and partial sums $V_{<t}$ depend solely on the finite visible codes and $(B,G,\text{earlier marks})$. Along the emitted subsequence, every output, including any first-acceptance fill round, carries an actual index in $[T]$. A $k$-round cell strategy restarting every $k$ outputs reads its active $\chi$-cell directly from the coordinate of $W_t$ indexed by the rounds emitted since its last restart. Both \lemref{lem:qual} and \lemref{lem:quant} therefore bound $R_k(\chi)$ uniformly in $\chi$ with the same margin $>0.27$. Taking $\inf_\chi$ establishes \thref{th:main}, including censored feedback, with $D^{\mathrm{Bor}}(\F)$ in place of $\D(\F)$. On countable domains both dimensions characterize the same learnable classes, without asserting $D^{\mathrm{Bor}}(\F)=\D(\F)$ numerically in general.

\end{document}